\documentclass[pdflatex,sn-mathphys-num]{sn-jnl}
\usepackage{graphicx}
\usepackage{amsmath,amssymb,amsfonts}
\usepackage{xurl}
\usepackage{booktabs}
\usepackage{placeins}
\newcommand{\mapf}{\ensuremath{\mathrm{mAP}_{50}}}
\newcommand{\mapall}{\ensuremath{\mathrm{mAP}_{50:95}}}
\newcommand{\apf}{\ensuremath{\mathrm{AP}_{50}}}
\newcommand{\aps}{\ensuremath{\mathrm{AP}_{\mathrm{S}}}}
\DeclareMathOperator{\clip}{clip}
\DeclareMathOperator{\sigmoid}{sigmoid}
\DeclareMathOperator{\catop}{Concat}
\DeclareMathOperator{\silu}{SiLU}

\begin{document}
\let\burl\url
\urlstyle{same}

\title[DeCoRF-Net]{DeCoRF-Net: Depth Consistency Enhancement and Cross-Modal Residual Fusion for Small Object Detection in UAV Imagery}

% Replace this anonymous byline when the authors confirm the order and affiliations.
% \author{Anonymous}
% \author*[1]{\fnm{Given name} \sur{Family name}}\email{email}
% \affil[1]{\orgdiv{Department}, \orgname{Institution}, \orgaddress{\city{City}, \country{Country}}}

\author[1]{\fnm{Jinqi} \sur{Bai}}
\author*[1]{\fnm{Chang} \sur{Liu}}\email{liu.chang.cn@ieee.org}
\author[1]{\fnm{Haimiao} \sur{Zhang}}
\author[2]{\fnm{Ligen} \sur{Shi}}
\author[1]{\fnm{Mohan} \sur{Xu}}
\author[1]{\fnm{Jun} \sur{Qiu}}

\affil[1]{\orgdiv{School of Computer}, \orgname{University of Beijing Information Science and Technology}, \orgaddress{\city{Beijing}, \country{China}}}
\affil[2]{\orgdiv{School of Computer Science}, \orgname{University of Inner Mongolia}, \orgaddress{\city{Inner Mongolia}, \country{China}}}

\abstract{Distant small objects occupy few pixels in UAV imagery and are difficult to distinguish from cluttered backgrounds. Monocular depth estimation on the full image can also blur their depth boundaries. To address these problems, we propose DeCoRF-Net, a small object detector that enhances depth consistency and uses residual fusion across modalities. A monocular depth estimator with fixed weights predicts depth for both the full image and overlapping patches. The coarse depth trend of the full image and the agreement between adjacent predictions in overlapping regions are used to calibrate the scale and offset of each patch. The calibrated predictions are then blended to produce an enhanced depth map. Two backbones with separate parameters encode the RGB image and the enhanced depth map. Both combine spatial and wavelet frequency information to capture appearance textures and relative geometry. Before multiscale feature fusion, the network pairs RGB and depth features at each level from P2 to P5. It computes a residual correction from each pair and adds it to the corresponding RGB features. On VisDrone2019-DET, DeCoRF-Net achieves 55.30\% \mapf{} and 35.44\% \mapall{}, exceeding the RGB baseline HSD-DETR by 1.88 and 1.72 percentage points, respectively. In the evaluation by object size, small object AP$_{s}$ increases by 1.71 percentage points. These results show that DeCoRF-Net improves small object detection in UAV imagery.}


\maketitle

\section{Introduction}\label{sec:intro}

Unmanned aerial vehicles (UAVs) provide images for traffic inspection, disaster assessment and monitoring of public spaces. In urban and suburban scenes from VisDrone2019~\cite{vis}, pedestrians, cyclists and vehicles often appear in dense groups. The same car can appear at very different scales as the viewing angle and camera distance change. In the distance, it may cover only a few pixels. Downsampling mixes its texture and edges with the background. Occlusion makes it harder to locate individual objects in a crowd.

One way to preserve detail is to run detection on features with high spatial resolution. QueryDet~\cite{querydet} first locates candidate regions on a coarse grid. It then processes fine features only in those regions to limit computation on the background. DETR~\cite{detr} formulates detection as a set prediction problem. It uses object queries to predict classes and bounding boxes directly. RT-DETR~\cite{rtdetr} separates interactions within each scale from fusion across scales. A selection step supplies the initial queries to the decoder. For aerial images, HSD-DETR~\cite{hsd} combines spatial filters with a discrete wavelet transform in the backbone. Local and global attention refine the features at the deepest stage. All these detectors rely on RGB input.

Where an object and its surroundings look alike, a change in relative depth can help locate its boundary. A monocular estimator can infer this cue from the RGB image without a separate sensor. DGQ-YOLO~\cite{dgq} introduces predicted depth into the backbone and feature pyramid. It varies the contribution of depth according to the local depth conditions. ED-DETR~\cite{ed} uses Depth Pro~\cite{depthpro} to predict a depth map and fuses its features with RGB features. For distant objects, the value of this extra input depends on how much local structure survives depth estimation.

When Depth Anything 3 (DA3)~\cite{da3} processes an entire image, it can use the layout of the scene. At a fixed input resolution, however, the depth boundary of a small object can disappear. Cropping the image lets the same object occupy more pixels at the input. Yet two crops can assign different depths to the same pixel because their predictions differ in scale and offset. Joining the crops can then leave visible seams. Miangoleh et al.~\cite{boost} combined predictions from several resolutions and image patches to retain both scene structure and local detail. PatchFusion~\cite{patch} learns to fuse depth maps and accounts for agreement in overlapping areas during training and inference.

We build DeCoRF-Net on HSD-DETR to preserve local depth changes while giving all patches a common reference. The design has three main components.

\begin{enumerate}
\item We estimate the scale and offset of all patches jointly. The broad depth pattern of the full image provides a reference. Shared pixels constrain neighboring patches. We blend the calibrated predictions at their original resolution.
\item Two backbones have the same architecture and separate weights. Both use spatial filters and wavelets to encode color and texture in one branch and relative depth in the other.
\item We pair the two feature maps at each level from P2 to P5. Each pair produces a residual correction to the RGB features before the detector aggregates information across scales.
\end{enumerate}

\section{Method}\label{sec:method}

\subsection{Overview}\label{sec:overview}

\begin{figure}[tbp]
\centering
\includegraphics[width=\linewidth]{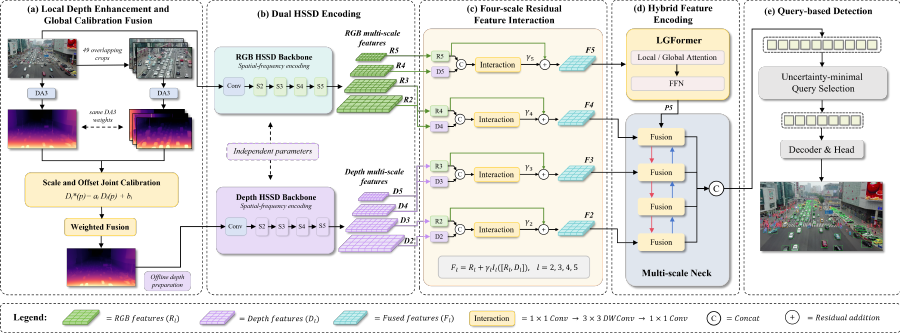}
\caption{Overview of DeCoRF-Net. The depth estimator runs offline. Separate RGB and depth backbones supply features at four scales. Each fusion module adds a correction to the RGB features before they enter the detection neck.}\label{fig:overview}
\end{figure}

Figure~\ref{fig:overview} shows how DeCoRF-Net prepares the depth input and detects objects. Given an RGB image \(I\), a pretrained DA3 model predicts depth for the entire image and for overlapping crops. Joint calibration and weighted blending yield a single depth map. We convert it to a single channel input \(D\) aligned with \(I\). Two HSSD backbones~\cite{hsd} encode the inputs separately. Each produces four feature maps.

The fusion modules pair features of the same resolution. The deepest output \(F_5\) passes through LG-Former~\cite{hsd}. The other three outputs, \(F_2\) to \(F_4\), go directly to the neck. The neck aggregates the four scales. A query selection module initializes the decoder, and the detection head predicts object classes and bounding boxes.

\subsection{Depth consistency enhancement}\label{sec:depth}

\subsubsection{Depth prediction for the full image and local patches}\label{sec:predict}

\begin{figure}[tbp]
\centering
\includegraphics[width=\linewidth]{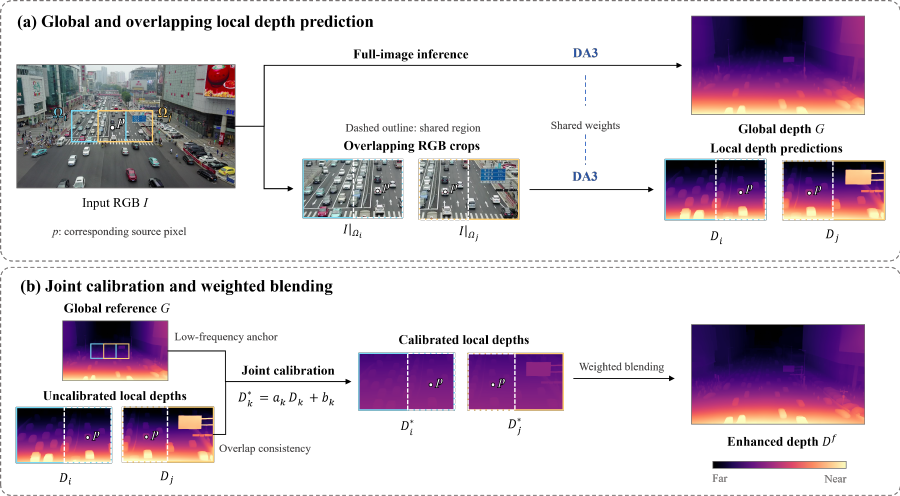}
\caption{Depth consistency enhancement. (a) DA3 estimates depth for the entire image and for overlapping crops. The marked pixel \(p\) appears in both crops. (b) Joint calibration uses the scene as a reference and matches the predictions in the overlap. Weighted blending produces the final map.}\label{fig:calibration}
\end{figure}

We use DA3Mono-Large~\cite{da3} with fixed weights for both predictions in Fig.~\ref{fig:calibration}a. The full image supplies a reference for the depth of the scene. A separate pass over each crop gives small objects a larger share of the input pixels. This helps preserve depth changes near their boundaries.

Let \(\Omega\) be the pixel domain of an image \(I\) of size \(H\times W\). A sliding window of size \(h\times w\) extracts \(N\) patches. Patch \(i\) covers \(\Omega_i\) and has its upper left corner at \(o_i\) in the original image. In each direction, the stride is smaller than the window size. We align the last window with the image boundary so that every pixel belongs to at least one patch.

Let \(\Phi\) denote the common estimator and \(\mathcal{R}_{a,b}\) bilinear resizing to \(a\times b\) pixels. The global prediction \(G\) and the local prediction \(\widetilde D_i\) are
\begin{equation}\label{eq:prediction}
 G=\mathcal{R}_{H,W}\bigl(\Phi(I)\bigr),\qquad
 \widetilde D_i=\mathcal{R}_{h,w}\bigl(\Phi(I|_{\Omega_i})\bigr),
 \quad i=1,\ldots,N .
\end{equation}
Here \(I|_{\Omega_i}\) is the RGB crop. We map each prediction back to the original image coordinates by setting \(D_i(p)=\widetilde D_i(p-o_i)\) for \(p\in\Omega_i\). At a pixel \(p\in\Omega_i\cap\Omega_j\), the values \(D_i(p)\) and \(D_j(p)\) refer to the same point. They can still differ because the estimator processes each crop independently.

\subsubsection{Joint calibration of patch depth}\label{sec:joint}

We use the shared pixels in Fig.~\ref{fig:calibration}b to fit one scale \(a_i\) and one offset \(b_i\) per patch. The calibrated depth is
\begin{equation}\label{eq:affine}
 D_i^{*}(p)=a_iD_i(p)+b_i,\qquad a_i>0 .
\end{equation}
A positive scale preserves the order of depths and the direction of local gradients. The offset shifts all depths in a patch by the same amount.

We normalize the inputs to improve the numerical conditioning of the fit. Let \(u\) be the median of \(G\) and \(m_i\) the minimum of \(D_i\). We set \(s_i\) to the difference between the 95th and 5th percentiles of \(D_i\), with a positive lower bound. The normalized reference \(g\), local prediction \(z_i\) and calibrated prediction \(T_i\) are
\begin{equation}\label{eq:normalize}
 g=\frac{G}{u},\qquad z_i=\frac{D_i-m_i}{s_i},\qquad T_i=A_i z_i+C_i .
\end{equation}
Both \(A_i\) and \(C_i\) have positive lower bounds, so \(T_i\) remains positive. We recover the original depth range with \(D_i^{*}=uT_i\). In Eq.~\eqref{eq:affine}, this gives \(a_i=uA_i/s_i\) and \(b_i=u(C_i-A_i m_i/s_i)\).

The first constraint matches the low frequency content of each patch to the corresponding region of \(g\). The second matches pairs of patches over their intersection \(\Omega_{ij}=\Omega_i\cap\Omega_j\). We define the two residuals as
\begin{equation}\label{eq:residuals}
\begin{aligned}
 e_{g,i}  &= \mathcal{S}_g\bigl(T_i-g|_{\Omega_i}\bigr),\\
 e_{o,ij} &= \mathcal{S}_o\bigl(T_i|_{\Omega_{ij}}-T_j|_{\Omega_{ij}}\bigr).
\end{aligned}
\end{equation}
The notation \(\cdot|_{\Omega'}\) restricts a map to \(\Omega'\). Both operators apply Gaussian smoothing followed by area downsampling. For \(\mathcal{S}_g\), we use a standard deviation of 4 pixels and a grid of \(32\times18\) samples. For \(\mathcal{S}_o\), the corresponding values are 3 pixels and \(16\times12\) samples. Adding the same offset to every patch leaves the overlap residuals unchanged. The global term fixes this ambiguity. Smoothing limits the influence of local errors in \(G\) on the fit.

Let \(\mathcal{E}\) contain all pairs of overlapping patches. We collect the unknowns in \(\theta=(A_1,C_1,\ldots,A_N,C_N)\). To initialize \(\theta_0\), we use the ratio of the median global depth in each patch to the median local prediction. We solve
\begin{equation}\label{eq:objective}
\begin{aligned}
 E_g &= \sum_{i=1}^{N}\mathcal{H}(e_{g,i}),\qquad
 E_o = \sum_{(i,j)\in\mathcal{E}}\mathcal{H}(e_{o,ij}),\\
 \theta^{*} &= \underset{\theta\in\mathcal{K}}{\arg\min}\,
 \left[E_g+\lambda_o E_o+\left\|\Lambda(\theta-\theta_0)\right\|_2^2\right].
\end{aligned}
\end{equation}
The function \(\mathcal{H}\) averages the Huber penalty~\cite{huber} over the sampled residuals. The penalty grows linearly for large errors, which limits the influence of outliers. We set the overlap weight \(\lambda_o\) to 2.25. A diagonal matrix \(\Lambda\) controls the penalty for deviations from \(\theta_0\). The feasible set \(\mathcal{K}\) restricts each scale to between 0.2 and 5 times its initial value.

We estimate all parameters together by iteratively reweighting a bounded least squares problem. Smoothing and downsampling enter only the fit. Once we have \(A_i\) and \(C_i\), we recover \(a_i\) and \(b_i\) and apply Eq.~\eqref{eq:affine} to the original local predictions.

\subsubsection{Weighted blending in overlapping regions}\label{sec:blend}

Small differences can remain after calibration. Figure~\ref{fig:calibration}b illustrates the case of two patches. In practice, every patch that covers pixel \(p\) contributes to its depth. We give more weight to pixels near the center of a patch. We also reduce the weight of a patch that disagrees with its neighbors. The resulting weight \(w_i(p)\) and the reliability factor \(r_i\) are
\begin{equation}\label{eq:weights}
\begin{aligned}
 w_i(p)&=r_i\left[\varepsilon_w+(1-\varepsilon_w)
 \sin^2\!\bigl(\pi\xi_i(p)\bigr)\sin^2\!\bigl(\pi\eta_i(p)\bigr)\right],\\
 r_i&=\clip_{[0.2,1]}\left(\left[1+
 \left(\frac{e_i}{0.05+0.05\,g_{\mathrm{med},i}}\right)^2\right]^{-1}\right).
\end{aligned}
\end{equation}
Here \(\xi_i(p)\) and \(\eta_i(p)\) are the normalized horizontal and vertical coordinates within patch \(i\). We use \(\varepsilon_w=0.02\) to keep the edge weights positive. The quantity \(e_i\) is the median absolute difference between the calibrated patch and its neighbors over their overlaps. The value \(g_{\mathrm{med},i}\) is the median of \(g\) in \(\Omega_i\). The operator \(\clip_{[a,b]}\) limits its argument to \([a,b]\). A larger \(e_i\) reduces \(r_i\) until it reaches its lower bound.

Let \(\mathcal{N}(p)=\{i\mid p\in\Omega_i\}\). The blended depth is
\begin{equation}\label{eq:blend}
 D_f(p)=\frac{\displaystyle\sum_{i\in\mathcal{N}(p)}w_i(p)D_i^{*}(p)}
 {\displaystyle\sum_{i\in\mathcal{N}(p)}w_i(p)} .
\end{equation}
The denominator in Eq.~\eqref{eq:blend} is positive everywhere because the windows cover the image and the edge weights are positive. A pixel covered by one patch keeps its calibrated depth. Where patches overlap, the weights determine their contributions. The full image supplies a common reference during calibration. All local detail in the blend comes from the patches.

Before encoding depth, we compute inverse depth \(Q\) at valid pixels. Let \(q_1\) and \(q_{99}\) be its 1st and 99th percentiles over these pixels. We form the detector input \(D\) as follows.
\begin{equation}\label{eq:inverse}
\begin{aligned}
 Q(p)&=\frac{1}{\max(D_f(p),\varepsilon)}, \qquad M(p)=1,\\
 D(p)&=
 \begin{cases}
 \clip_{[0,1]}\!\left(\dfrac{Q(p)-q_1}{q_{99}-q_1}\right)
 & M(p)=1,\ q_{99}-q_1>\varepsilon,\\[5pt]
 0.5 & M(p)=1,\ q_{99}-q_1\leq\varepsilon,\\
 0 & M(p)=0 .
 \end{cases}
\end{aligned}
\end{equation}
We set \(\varepsilon=10^{-6}\). The mask \(M\) equals one where depth is finite and positive. Invalid pixels and padding receive zero. Nearby points have larger values in \(D\). If the percentile range is too narrow, every valid pixel receives 0.5. We apply the same geometric transformations to the RGB image, depth map and mask during training.

\subsection{Spatial and wavelet encoding of RGB and depth}\label{sec:encoder}

\subsubsection{Separate backbones for RGB and depth}\label{sec:backbone}

Color, texture and lighting all affect local RGB values. In a depth map, the local signal comes mainly from differences between estimated surfaces. Concatenating the inputs at the first layer would force them to share the same set of early filters. We instead use two backbones with matching stages. Separate parameters allow the filters and wavelet weights to differ between modalities.

Let \(\mathcal{B}_R\) and \(\mathcal{B}_D\) denote the RGB and depth backbones. Their outputs at level \(\ell\) are \(R_\ell\) and \(D_\ell\), respectively.
\begin{equation}\label{eq:backbones}
 \{R_\ell\}=\mathcal{B}_R(I),\qquad
 \{D_\ell\}=\mathcal{B}_D(M\odot D),\qquad
 \ell\in\{2,3,4,5\}.
\end{equation}
The symbol \(\odot\) denotes elementwise multiplication. The mask sets invalid depth values to zero. Both backbones produce features at strides of 4, 8, 16 and 32 pixels, with 128, 256, 384 and 384 channels, respectively. Each pair has the same spatial dimensions and channel count.

We initialize the depth backbone from the RGB backbone. For the first convolution, we sum the weights over the three input channels. At initialization, this gives the same response as applying the original filters to three copies of the depth map. The two backbones then keep separate parameters.

\subsubsection{Spatial and wavelet branches}\label{sec:wavelet}

\begin{figure}[tbp]
\centering
\includegraphics[width=\linewidth]{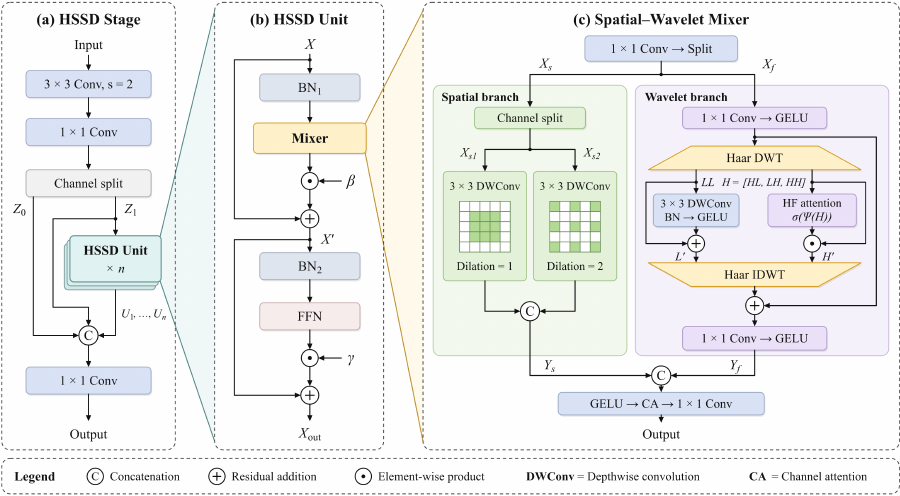}
\caption{Structure of the HSSD backbone. (a) Each stage contains a sequence of HSSD units. (b) Each unit applies a mixer and a feedforward network with separate residual connections. (c) The mixer combines spatial filtering and wavelet decomposition.}\label{fig:hssd}
\end{figure}

Figure~\ref{fig:hssd} shows the structure of an HSSD stage. A projection first adjusts the channel count. The stage splits the channels into two groups. One passes through a sequence of HSSD units. The other bypasses these units. The stage concatenates the bypass features and the unit outputs, then projects the result to the required number of channels.

An HSSD unit takes an input \(X\) and applies two residual updates,
\begin{equation}\label{eq:unit}
\begin{aligned}
 X' &= X+\beta\odot\operatorname{Mixer}\bigl(\mathrm{BN}_1(X)\bigr),\\
 X_{\mathrm{out}} &= X'+\gamma\odot\mathrm{FFN}\bigl(\mathrm{BN}_2(X')\bigr).
\end{aligned}
\end{equation}
The mixer acts on the output of batch normalization (BN). A feedforward network (FFN) processes the intermediate features \(X'\) after a second normalization. The vectors \(\beta\) and \(\gamma\) provide a learned scale for each channel.

The mixer projects the features with a \(1\times1\) convolution and splits them into \(X_s\) and \(X_f\). The spatial branch divides \(X_s\) into two groups, \(X_{s,1}\) and \(X_{s,2}\). It applies a \(3\times3\) depthwise convolution to each group, with dilation rates of 1 and 2. Concatenating the results gives \(Y_s\). The two filters cover different neighborhoods without reducing spatial resolution.

The wavelet branch applies Haar filters along both spatial axes~\cite{wavelet}. The discrete wavelet transform (DWT) decomposes the projected input into four subbands. The \(LL\) band captures gradual changes. The \(HL\), \(LH\) and \(HH\) bands capture local changes in different directions. We stack the latter three along the channel dimension to form \(H\). A learned gate weights their coefficients at each location. A depthwise convolution, batch normalization and GELU provide a residual update to the \(LL\) band. An inverse transform (IDWT) then reconstructs the features. We write these operations as
\begin{equation}\label{eq:wavelet}
\begin{aligned}
 (X_{LL},H)&=\mathrm{DWT}\bigl(P_f(X_f)\bigr),\\
 L'&=X_{LL}+\varphi_L(X_{LL}),\\
 H'&=H\odot\sigmoid\bigl(\Psi(H)\bigr),\\
 V_{\mathrm{rec}}&=\mathrm{IDWT}(L',H').
\end{aligned}
\end{equation}
Here \(P_f\) is the input projection and \(\varphi_L\) is the residual transform of the \(LL\) band. The transform \(\Psi\) uses two \(1\times1\) convolutions with batch normalization and ReLU between them. We add the reconstruction \(V_{\mathrm{rec}}\) to \(P_f(X_f)\) and project the sum to obtain \(Y_f\).

The mixer concatenates \(Y_s\) and \(Y_f\), applies GELU and uses global average pooling to compute channel attention. A final \(1\times1\) convolution produces the output. In the depth backbone, the two branches encode local depth transitions and their orientation. Separate weights for the two backbones let the same architecture respond to different patterns in texture and geometry.

\subsection{Residual fusion across modalities at multiple scales}\label{sec:fusion}

\subsubsection{Channel mixing and local filtering}\label{sec:interaction}

The same object covers more feature positions at P2 and P3 than at P4 and P5. The finer levels can retain local depth changes around small objects. The coarser levels provide context from a larger part of the scene. We therefore combine RGB and depth at each level before aggregating features across scales. Each level has its own weights.

\begin{figure}[tbp]
\centering
\includegraphics[width=\linewidth]{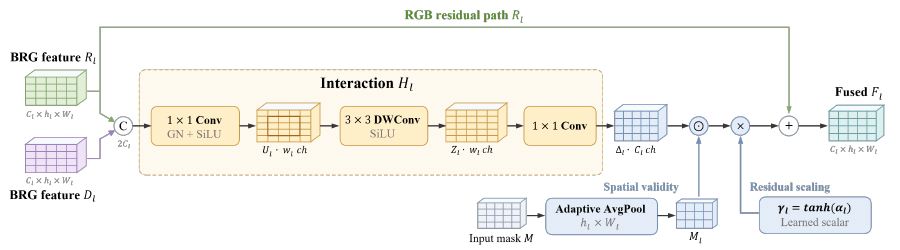}
\caption{Residual fusion at level \(\ell\). The interaction module \(H_\ell\) computes a correction from paired RGB and depth features. The pooled mask and a learned scalar control how much of the correction reaches the RGB path.}\label{fig:fusion}
\end{figure}

At level \(\ell\), both \(R_\ell\) and \(D_\ell\) have \(C_\ell\) channels. A \(1\times1\) convolution mixes their channels at each position and reduces the width to \(w_\ell\). A depthwise filter then collects information from a \(3\times3\) neighborhood in each channel. A second projection restores the original channel count. The resulting correction \(\Delta_\ell\) has the same shape as \(R_\ell\).
\begin{equation}\label{eq:interaction}
\begin{aligned}
 U_\ell &= \silu\!\left(\mathrm{GN}\!\left(P_{\ell,1}
 \bigl(\catop(R_\ell,D_\ell)\bigr)\right)\right),\\
 Z_\ell &= \silu\bigl(K_\ell(U_\ell)\bigr),\qquad
 \Delta_\ell=P_{\ell,2}(Z_\ell).
\end{aligned}
\end{equation}
Here \(\catop\) joins the channels. The operators \(P_{\ell,1}\) and \(P_{\ell,2}\) are the two pointwise projections. The depthwise convolution \(K_\ell\) preserves spatial resolution. We use group normalization (GN) and the SiLU activation. From P2 to P5, \(w_\ell\) takes the values 32, 64, 96 and 96. In Fig.~\ref{fig:fusion}, \(H_\ell\) denotes the full transformation from the concatenated features to \(\Delta_\ell\).

\subsubsection{Validity mask and residual update}\label{sec:mask}

The mask determines where depth can contribute. A learned coefficient controls the size of the correction at each level. The RGB features reach the addition node directly.
\begin{equation}\label{eq:fusion}
\begin{aligned}
 M_\ell &= \operatorname{AvgPool}\bigl(M,(h_\ell,W_\ell)\bigr),\\
 F_\ell &= R_\ell+\gamma_\ell(M_\ell\odot\Delta_\ell),\qquad
 \gamma_\ell=\tanh(\alpha_\ell).
\end{aligned}
\end{equation}
Adaptive average pooling resizes \(M\) to the feature height \(h_\ell\) and width \(W_\ell\). Each entry of \(M_\ell\) is the fraction of valid pixels in the corresponding region. All channels share this value. If the region contains no valid depth, its correction vanishes.

We initialize the scalar \(\alpha_\ell\) to zero at every level. Equation~\eqref{eq:fusion} then gives \(F_\ell=R_\ell\) at the start of training. The detection loss guides the interaction module and the scalar at each level. The correction can therefore grow as training proceeds.

Fusion preserves the spatial dimensions and the number of channels. The neck takes \(F_2\), \(F_3\) and \(F_4\) as lateral inputs. Inside the RGB backbone, the next stage still receives the original RGB features. Each backbone thus builds its deeper representations from its own earlier features.

\FloatBarrier
\section{Experiments and results}\label{sec:experiments}

\subsection{Experimental setup}\label{sec:setup}

\paragraph*{Datasets.}
VisDrone2019-DET~\cite{vis} contains UAV images taken from different altitudes and viewing angles. Its ten classes include pedestrians, cars and trucks. Crowded scenes, clutter and changes in lighting make it difficult to locate small objects. AI-TOD~\cite{aitod} contains eight classes in aerial images, including vehicles, ships and storage tanks. Most objects measure less than 16 pixels across. We use VisDrone to study detection in varied urban scenes and AI-TOD to examine objects at very small scales.

\paragraph*{Depth preparation.}
We ran the experiments on an NVIDIA GeForce RTX 4090 with 24 GB of memory and an Intel Xeon Gold 6430 CPU. The software environment comprised Ubuntu 20.04, Python 3.8, PyTorch 2.0.0 and CUDA 11.8.

We generated the depth maps offline with DA3Mono-Large. The estimator used the same fixed weights for each crop and the full image. We resized each input so that its longer side measured 504 pixels. The patch height and width were one quarter of the corresponding image dimensions, rounded up. Adjacent windows overlapped by 50\% in each direction. We calibrated and blended the patches as described in Sect.~\ref{sec:depth}. We then normalized inverse depth to \([0,1]\) using the 1st and 99th percentiles over valid pixels in the image. For each training sample, we loaded the cached depth map and validity mask together with the RGB image and its bounding boxes.

\paragraph*{Detector training.}
We initialized the detector with the trained RGB weights of HSD-DETR. We copied the backbone to the depth branch and summed the input channels of its first convolution, as described in Sect.~\ref{sec:backbone}. All residual coefficients started at zero. We kept the original detector weights and its batch normalization statistics fixed. Only the depth backbone and the fusion modules at P2 to P5 received updates.

Training ran for 30 epochs with batches of four images at \(640\times640\) pixels. We used AdamW~\cite{adamw} with an initial learning rate of \(2\times10^{-4}\), a weight decay of \(10^{-4}\) and a cosine schedule. Scaling, translation and horizontal flipping acted on the image, depth, mask and boxes together. When resampling depth, we used the validity mask to weight the interpolation. This limited the contribution of invalid pixels to nearby values.

\paragraph*{Evaluation.}
We report precision \(P\), recall \(R\), mean average precision (mAP) and average precision for small objects (\aps{}). At an intersection over union (IoU) threshold of 0.50, \mapf{} is the mean of the class AP values. We compute \mapall{} over ten IoU thresholds from 0.50 to 0.95 in steps of 0.05. For VisDrone, we follow the COCO protocol~\cite{coco} for \aps{}. A small object has a box area of at most \(32^2\) square pixels in the original image. We use the same ten IoU thresholds and allow up to 100 detections per image. For AI-TOD, we use the size ranges defined for that dataset~\cite{aitod}.

\subsection{Results on VisDrone2019-DET}\label{sec:vis}

Table~\ref{tab:vis} lists detection scores and parameter counts. We evaluated HSD-DETR and both versions of DeCoRF-Net at the same input size with the same evaluation code.

\begin{table}[!htbp]
\caption{Detection results on VisDrone2019-DET. Scores are percentages. Parameter counts are in millions and cover the detector only.}\label{tab:vis}
\centering
\footnotesize
\setlength{\tabcolsep}{0pt}
\begin{tabular*}{\linewidth}{@{\extracolsep{\fill}}lrrrrrr@{}}
\toprule
Method & \(P\) & \(R\) & \mapf & \mapall & \aps & Params\\
\midrule
YOLOv8m~\cite{y8}                  & 53.20 & 42.20 & 43.00 & 26.20 & 13.60 & 25.85\\
YOLO11m~\cite{y11}                 & 56.00 & 43.60 & 45.20 & 27.70 & 15.60 & 20.04\\
YOLO26m~\cite{y26,y26_weights}     & 58.53 & 43.96 & 44.96 & 26.71 & 17.09 & 20.36\\
RT-DETR~\cite{rtdetr}   & 59.70 & 44.70 & 45.90 & 28.00 & 21.10 & 19.80\\
VRF-DETR~\cite{vrf}               & 63.40 & 50.20 & 51.40 & 31.80 & 21.22 & \textbf{13.50}\\
FBR-DETR~\cite{fbr}               & \textbf{66.00} & 50.10 & 51.20 & 32.60 & 23.50 & 13.70\\
CSFPR-RTDETR~\cite{csfpr}         & 63.26 & 51.52 & 52.52 & 32.78 & 22.84 & 14.09\\
\midrule
HSD-DETR~\cite{hsd}               & 64.58 & 51.99 & 53.43 & 33.72 & 23.46 & 15.09\\
DeCoRF-Net (global depth)         & 64.42 & 52.41 & 53.90 & 34.23 & 24.08 & 25.19\\
DeCoRF-Net (enhanced depth)       & 65.83 & \textbf{53.82} & \textbf{55.30} & \textbf{35.44} & \textbf{25.17} & 25.19\\
\bottomrule
\end{tabular*}
\par\smallskip

\end{table}

DeCoRF-Net with enhanced depth has the highest recall, \mapf{}, \mapall{} and \aps{} in Table~\ref{tab:vis}. Its precision of 65.83\% is 0.17 percentage points below that of FBR-DETR. Relative to HSD-DETR, recall increases by 1.83 points and \aps{} by 1.71 points.

With the architecture fixed, we replaced global depth with enhanced depth. This raised \mapf{} from 53.90\% to 55.30\%, \mapall{} from 34.23\% to 35.44\% and \aps{} from 24.08\% to 25.17\%. Both versions have 25.19 million detector parameters. The extra backbone and fusion modules account for the increase of 10.10 million over HSD-DETR.

\begin{figure}[!htbp]
\centering
\includegraphics[width=\linewidth]{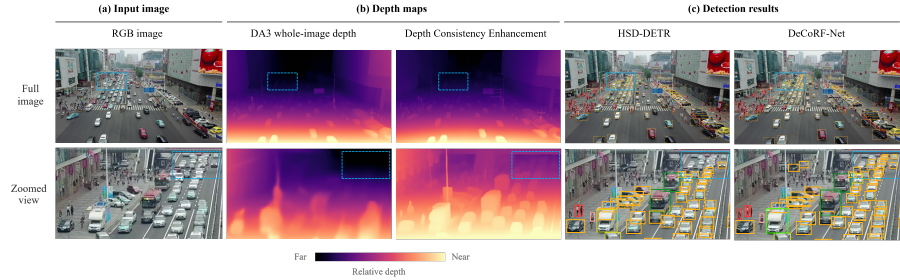}
\caption{Depth estimates and detections in a VisDrone traffic scene. The lower row enlarges the area outlined in blue. The two depth maps in each row share a color scale.}\label{fig:visdepth}
\end{figure}

Figure~\ref{fig:visdepth} shows how the depth maps differ in a busy intersection. Several distant vehicles merge with the road in the global depth map. Calibration and blending sharpen their outlines. In the upper right of the crop, DeCoRF-Net detects several vehicles that HSD-DETR misses.

\begin{figure}[!htbp]
\centering
\includegraphics[width=\linewidth,height=0.75\textheight,keepaspectratio]{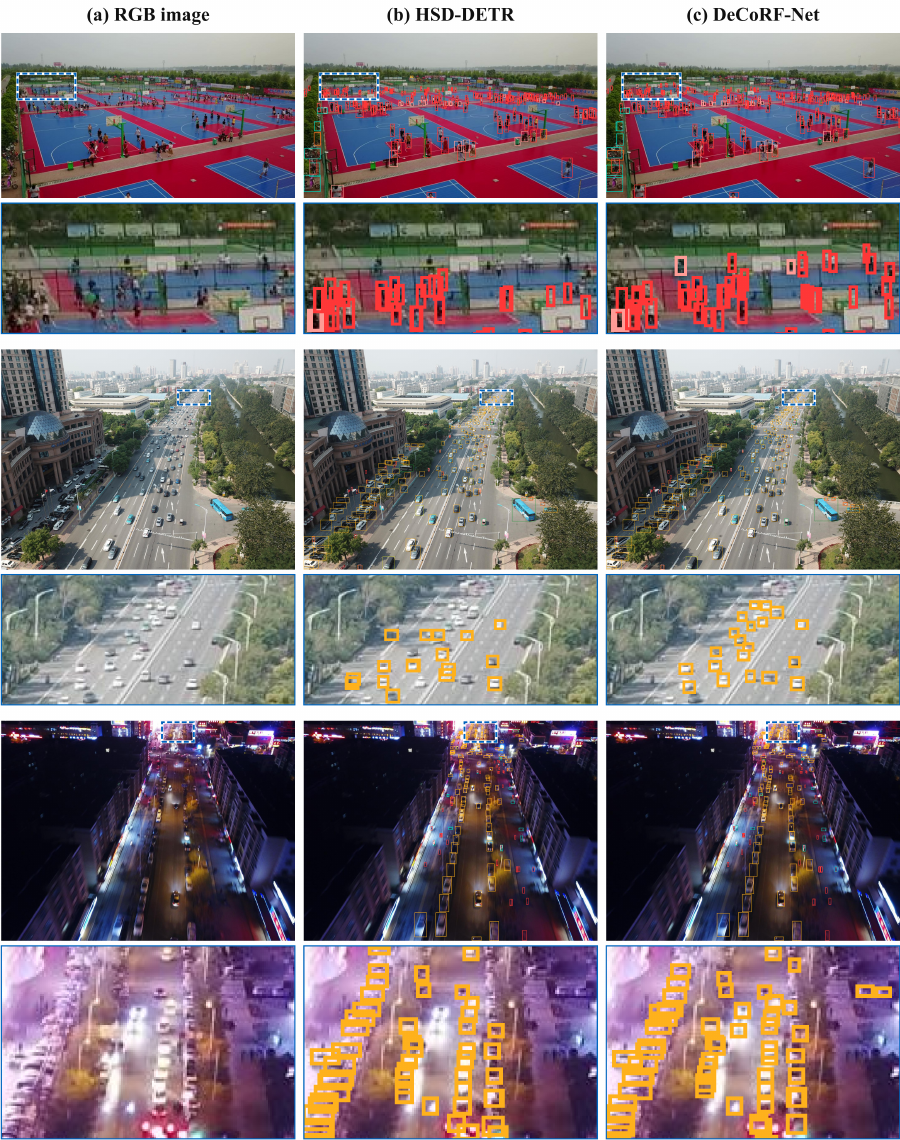}
\caption{Detections on VisDrone at a basketball court, on a road in daylight and on a street at night. Each scene is followed by a closer view of the blue box. The columns show (a) the RGB image, (b) HSD-DETR and (c) DeCoRF-Net.}\label{fig:visscenes}
\end{figure}

In Fig.~\ref{fig:visscenes}, people at the far end of the basketball court occupy only a few pixels. Some blend into the fence behind them. DeCoRF-Net detects more people along the fence and on the far court. On the daytime road, vehicles appear smaller and closer together in the distance. The crop shows that DeCoRF-Net separates more of these vehicles.

At night, both models detect most of the queue on the left. In the center of the crop, DeCoRF-Net separates two cars despite the glare from their headlights. Depth cues appear to help where glare obscures the outlines of nearby vehicles.

\subsection{Results on AI-TOD}\label{sec:aitod}

To further verify the performance of the proposed method in the task of aerial small-object detection, we conduct additional experiments on the AI-TOD dataset. Table~\ref{tab:aitod} summarizes the detection results obtained with different models. The average precision at an IoU threshold of 0.5 (\apf{}) is adopted for evaluation of each category, while precision (P), recall (R), and \mapf{} are used to measure the overall performance.

\begin{table}[!htbp]
\caption{Detection results on AI-TOD (\%). The eight class columns report \apf{}. }\label{tab:aitod}
\centering
\footnotesize
\setlength{\tabcolsep}{0pt}
\begin{tabular*}{\linewidth}{@{\extracolsep{\fill}}l*{11}{r}@{}}
\toprule
Model & AI & BR & ST & SH & SP & VE & PE & WM & \(P\) & \(R\) & \mapf\\
\midrule

YOLOv8m~\cite{y8} & 49.1 & 47.2 & 64.4 & 67.3 & 33.1 & 65.0 & 23.8 & 19.5 & 61.4 & 42.4 & 46.2\\
YOLO11m~\cite{y11} & 65.7 & 49.8 & 71.3 & 71.7 & 41.4 & 70.2 & 31.2 & 26.8 & 63.6 & 52.9 & 53.5\\
RT-DETR~\cite{rtdetr} & 57.7 & 47.7 & 65.3 & 74.2 & 38.0 & 67.4 & 33.7 & 24.4 & 62.8 & 52.2 & 51.0\\
CSFPR-RTDETR~\cite{csfpr} & 58.4 & 54.7 & 70.3 & 75.1 & 42.0 & 71.4 & 40.9 & 30.5 & 64.1 & 57.1 & 55.4\\
YOLO26m~\cite{y26} & 65.2 & 55.8 & \textbf{87.9} & 82.1 & \textbf{47.8} & \textbf{66.0} & 37.5 & 21.8 & 65.5 & 60.6 & 58.0\\
HSD-DETR~\cite{hsd} & 65.1 & 58.2 & 85.1 & 82.1 & 41.4 & 63.2 & 40.0 & 22.0 & 65.5 & 58.6 & 57.1\\
DeCoRF-Net & \textbf{66.0} & \textbf{58.8} & 85.7 & \textbf{82.3} & 41.8 & 64.6 & \textbf{41.7} & \textbf{24.1} & \textbf{66.2} & \textbf{61.0} & \textbf{58.1}\\
\bottomrule
\end{tabular*}
\par\smallskip
\begin{minipage}{\linewidth}\footnotesize
AI denotes airplane, BR bridge, ST storage tank, SH ship, SP swimming pool, VE vehicle, PE person and WM windmill.
\end{minipage}
\end{table}

As shown in Table~\ref{tab:aitod}, DeCoRF-Net reaches 66.2\% precision, 61.0\% recall and 58.1\% \mapf{}. The gains over HSD-DETR are 0.7, 2.4 and 1.0 percentage points, respectively. Recall shows the largest change. All eight classes gain in \apf{}. The largest gains are 2.1 points for windmills, 1.7 for people and 1.4 for vehicles.

DeCoRF-Net and YOLO26m have similar \mapf{} scores of 58.1\% and 58.0\%, respectively. The differences are larger for individual classes. DeCoRF-Net has higher \apf{} for airplanes, bridges, ships, people and windmills. Its margins for bridges and people are 3.0 and 4.2 points. YOLO26m has higher scores for storage tanks, swimming pools and vehicles.

\begin{figure}[!htbp]
\centering
\includegraphics[width=\linewidth,height=0.75\textheight,keepaspectratio]{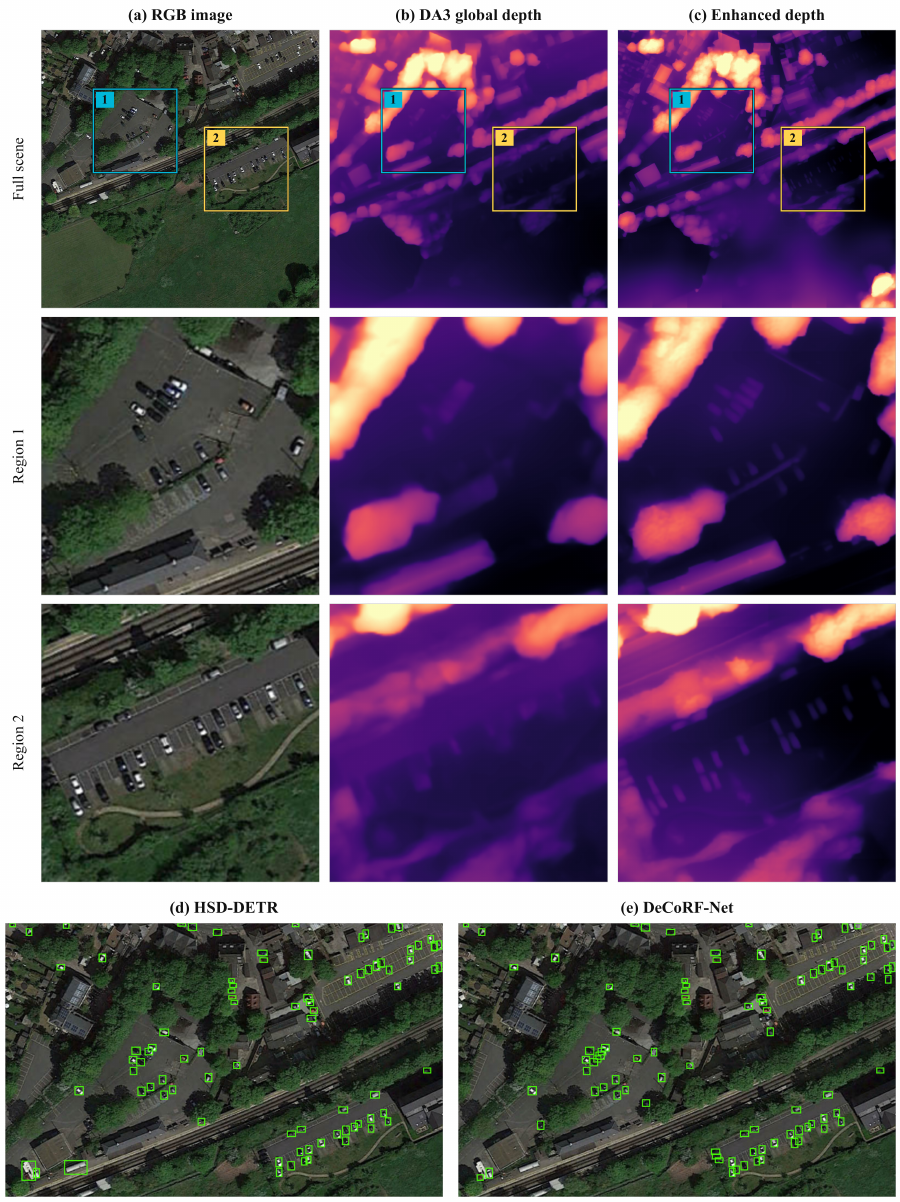}
\caption{Depth and detection in an overhead view from AI-TOD. Columns (a), (b) and (c) show the RGB image, global depth and enhanced depth. Regions 1 and 2 show vehicles on a road and in rows. Panels (d) and (e) show detections by HSD-DETR and DeCoRF-Net.}\label{fig:aidepth}
\end{figure}

Figure~\ref{fig:aidepth} shows what changes in an overhead view. In region 1, several vehicles are hard to distinguish from the road in the global depth map. After enhancement, their outlines follow the positions of the vehicles in the RGB image. In region 2, the gaps between parked vehicles become more distinct. The enhanced map retains the layout of buildings, roads and vegetation across the scene. Panels (d) and (e) show the corresponding detections.

\begin{figure}[!htbp]
\centering
\includegraphics[width=\linewidth]{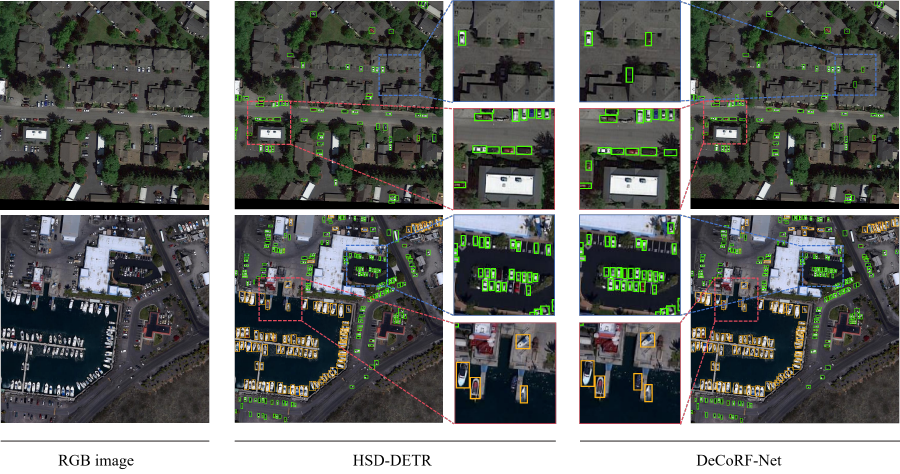}
\caption{Detections in a residential area (top) and at a dock (bottom) on AI-TOD. The columns show the RGB image, HSD-DETR and DeCoRF-Net. Blue and red outlines link each crop to its location in the scene.}\label{fig:aiscenes}
\end{figure}

In the residential area in Fig.~\ref{fig:aiscenes}, HSD-DETR detects the bright white vehicle in the blue box. It misses some dark vehicles that blend into the road. DeCoRF-Net picks out several of these dark vehicles. At the dock, DeCoRF-Net separates more of the closely parked vehicles in the blue box. It also detects a small dark boat in the red box that HSD-DETR misses.

\FloatBarrier
\subsection{Ablation study on VisDrone2019-DET}\label{sec:ablation}

The foregoing experiments demonstrate the overall detection performance of DeCoRF-Net. In this section, we investigate the respective effects of depth input, feature encoding, and cross-modal fusion on the VisDrone2019-DET dataset. In Table~\ref{tab:ablation}, A is the RGB baseline HSD-DETR. Every variant with depth starts from the same HSD-DETR checkpoint. We kept the data split, detector input size, frozen layers, training budget and checkpoint selection rule fixed.

\paragraph*{Depth input and calibration.}
We tested four depth inputs to determine how local detail and consistency affect detection. AB uses the global DA3 prediction. AC blends local predictions directly. AD first calibrates each patch against the broad depth pattern of the full image. AE adds the constraint that adjacent patches agree where they overlap. AE is the complete DeCoRF-Net model. The four variants share the same depth backbone, fusion modules, DA3 weights, input resolution and normalization. AC, AD and AE also use the same blending procedure.

\begin{table}[!htbp]
\caption{Ablation results on VisDrone2019-DET. All scores are percentages. The last column gives the number of detector parameters in millions.}\label{tab:ablation}
\centering
\footnotesize
\setlength{\tabcolsep}{0pt}
\begin{tabular*}{\linewidth}{@{\extracolsep{\fill}}llrrrr@{}}
\toprule
ID & Configuration & \mapf & \mapall & \aps & Params\\
\midrule
\multicolumn{6}{@{}l}{\textit{Depth input and calibration}}\\
\addlinespace[2pt]
A & HSD-DETR (RGB baseline) & 53.43 & 33.72 & 23.46 & 15.09\\
AB & Global DA3 depth & 53.90 & 34.23 & 24.08 & 25.19\\
AC & Blending without calibration & 54.68 & 34.71 & 24.48 & 25.19\\
AD & Global reference alone & 54.39 & 34.49 & 24.20 & 25.19\\
AE & DeCoRF-Net (joint calibration) & \textbf{55.30} & \textbf{35.44} & \textbf{25.17} & 25.19\\
\midrule
\multicolumn{6}{@{}l}{\textit{Depth encoding and fusion with enhanced depth}}\\
\addlinespace[2pt]
AEF & Pooling in place of the depth backbone & 53.43 & 33.72 & 23.46 & 15.37\\
AEG & Direct fusion & 54.74 & 35.03 & 24.44 & 25.19\\
AEH & Fusion at P2 only & 54.77 & 35.02 & 24.81 & 15.37\\
AEI & No \(3\times3\) depthwise filter in fusion & 55.04 & 35.19 & 25.12 & 25.19\\
\bottomrule
\end{tabular*}
\end{table}

Adding global depth to the RGB baseline raises \mapf{} by 0.47 percentage points, \mapall{} by 0.51 points and \aps{} by 0.62 points. Blending local estimates directly (AC) raises all three scores further. The gain in \aps{} from 24.08\% to 24.48\% suggests that the crops retain useful detail lost when resizing the entire image.

Calibration against the global reference alone (AD) gives slightly lower scores than direct blending (AC). One possible explanation is that fitting patches independently transfers errors from the global map. The fit also leaves differences between neighboring patches unconstrained. Adding the overlap term (AE) raises \mapf{}, \mapall{} and \aps{} over AD by 0.91, 0.95 and 0.97 points, respectively. The shared pixels thus contribute information beyond the global reference.

\paragraph*{Depth encoding.}
The remaining variants all use the enhanced depth map from AE. AEF tests whether simple downsampling can replace the HSSD depth backbone. We resize the same map to the resolutions of P2 through P5 by averaging only valid pixels. A \(1\times1\) convolution at each level maps each depth value to the channel count of the corresponding RGB features. The usual fusion modules then receive these four maps.

AEF matches the RGB baseline on all three metrics to the precision shown in Table~\ref{tab:ablation}. Pooling can average a small object together with its background. A pointwise projection has no access to neighboring pixels to recover that structure. The HSSD backbone learns spatial and wavelet filters at successive resolutions.

\paragraph*{Residual update.}
AEG retains the interaction module but sends its output directly to the neck wherever depth is valid. It keeps the RGB features where all depth values are invalid. In regions with partial coverage, it blends the two outputs in proportion to the valid fraction. This removes both the RGB bypass at valid positions and the residual coefficient that starts at zero.

Direct fusion improves on the RGB baseline. It still trails AE by 0.56 points in \mapf{}, 0.41 points in \mapall{} and 0.73 points in \aps{}. Retaining the RGB path lets the detector adjust the strength of the depth correction while preserving the original appearance features.

\paragraph*{Choice of fusion levels.}
Small objects occupy the most feature positions at P2. Further downsampling can obscure their depth boundaries. We tested whether the coarser levels contribute useful context and measured the cost in parameters. AEH stops the depth backbone at P2 and fuses the two modalities only there. The RGB backbone, neck and detection head retain all four levels.

AEH adds 0.28 million parameters to the RGB baseline and improves \aps{} by 1.35 points. Extending fusion to all four levels adds a further 0.53 points in \mapf{}, 0.42 points in \mapall{} and 0.36 points in \aps{}. P2 therefore accounts for much of the gain in small object detection. The coarser features still improve all three scores.

\paragraph*{Local filtering.}
AEI replaces the \(3\times3\) depthwise convolution in the interaction module with an identity mapping. The pointwise projections can still mix channels at each location. The residual update remains in place. This change reduces \mapf{}, \mapall{} and \aps{} by 0.26, 0.25 and 0.05 points, respectively. The neighborhood filter provides a modest gain, with the smallest difference in \aps{}.

Of the nine configurations, the complete model achieves the highest scores on all three metrics. Joint calibration improves the depth input, and the learned depth backbone extracts more useful features than pooling alone. The comparison with AEH also identifies the cost of using depth at the three coarser levels.

\FloatBarrier
\section{Conclusion}\label{sec:conclusion}

A small object can lose its depth boundary when an aerial image is resized for monocular depth estimation. DeCoRF-Net uses overlapping crops to preserve these local changes. It fits the scale and offset of each crop using both the scene layout and the pixels shared with neighboring crops. Separate backbones then encode appearance and relative depth with spatial filters and wavelets. The detector uses the paired features at each scale to correct the RGB features.

On VisDrone2019-DET, DeCoRF-Net achieves 55.30\% \mapf{}, 35.44\% \mapall{} and 25.17\% \aps{}. The gains over HSD-DETR are 1.88, 1.72 and 1.71 percentage points, respectively. On the AI-TOD, \mapf{} reaches 58.1\% and recall reaches 61.0\%. All eight classes improve in \apf{} over the RGB baseline. The VisDrone ablations show that fitting each patch to the global map alone performs slightly worse than blending the local predictions directly. Enforcing agreement in the overlaps raises \aps{} from 24.20\% to 25.17\%.

Repeated depth estimation on overlapping crops takes time, and a separate depth backbone adds parameters to the detector. Fusion at P2 alone improves \aps{} by 1.35 points with only 0.28 million additional parameters. This result suggests a way to reduce the cost of depth processing. Future work will examine how to select image regions for local depth estimation, simplify the depth encoder and choose which feature levels need depth.

\clearpage
\backmatter

% Add funding, competing interests, data and code availability, and author
% contributions here after the authors confirm the relevant statements.

\begingroup
\interlinepenalty=10000
\bibliography{sn-bibliography}
\endgroup
\end{document}